\documentclass[conference]{IEEEtran}
\IEEEoverridecommandlockouts
\usepackage{cite}
\usepackage{amsmath,amssymb,amsfonts}
\usepackage{algorithmic}
\usepackage{graphicx}
\usepackage{textcomp}
\usepackage{xcolor}

\usepackage{cite}
\usepackage{amsmath,amssymb,amsfonts}
\usepackage{algorithmic}
\usepackage{graphicx}
\usepackage{textcomp}
\usepackage{xcolor}
\def\BibTeX{{\rm B\kern-.05em{\sc i\kern-.025em b}\kern-.08em
    T\kern-.1667em\lower.7ex\hbox{E}\kern-.125emX}}

\usepackage{booktabs}
\usepackage{multirow}
\usepackage{makecell}
\usepackage[table]{xcolor}
\usepackage{colortbl}
\usepackage{array}
\usepackage[table]{xcolor}
\usepackage{multirow}
\usepackage{makecell}
\usepackage[normalem]{ulem} 
\usepackage{array}

\definecolor{FogHdr}{RGB}{145,170,220}
\definecolor{RainHdr}{RGB}{186,221,168}
\definecolor{SnowHdr}{RGB}{246,216,105}
\definecolor{AvgHdr}{RGB}{243,157,168}
\definecolor{CompHdr}{RGB}{139,229,220}

\definecolor{FogCell}{RGB}{210,224,246}
\definecolor{RainCell}{RGB}{210,238,207}
\definecolor{SnowCell}{RGB}{251,240,183}
\definecolor{AvgCell}{RGB}{246,205,211}
\definecolor{CompCell}{RGB}{195,241,236}

\newcommand{\tred}[1]{\textcolor{red}{\textbf{#1}}}
\newcommand{\tblue}[1]{\textcolor{blue}{\textbf{#1}}}
\newcommand{\torange}[1]{\textcolor{orange}{\textbf{#1}}}
\newcommand{\tul}[1]{\uline{\textbf{#1}}}

\newcommand{\fog}[1]{\cellcolor{FogCell}#1}
\newcommand{\rain}[1]{\cellcolor{RainCell}#1}
\newcommand{\snow}[1]{\cellcolor{SnowCell}#1}
\newcommand{\avg}[1]{\cellcolor{AvgCell}#1}
\newcommand{\comp}[1]{\cellcolor{CompCell}#1}

\usepackage[utf8]{inputenc}

\def\BibTeX{{\rm B\kern-.05em{\sc i\kern-.025em b}\kern-.08em
    T\kern-.1667em\lower.7ex\hbox{E}\kern-.125emX}}
\begin{document}

\title{DCDformer: All-in-One Weather Restoration with\\ Cross-Scale Linear Log-Normal Attention}

\author{\IEEEauthorblockN{Linge Li}
\IEEEauthorblockA{\textit{University of Science and Technology of China} \\
\textit{Anhui Institute of Optics and Fine Mechanics}\\
Hefei, China \\
llg1103@mail.ustc.edu.cn}
\and
\IEEEauthorblockN{Chao Mu}
\IEEEauthorblockA{\textit{Anhui Institute of Optics and Fine Mechanics} \\
Hefei, China \\
muchaohf@mail.ustc.edu.cn}
\and
\IEEEauthorblockN{Jiyu Wang}
\IEEEauthorblockA{\textit{Anhui Institute of Optics and Fine Mechanics} \\
\textit{University of Science and Technology of China}\\
Hefei, China \\
seasonrain@mail.ustc.edu.cn}
\and
\IEEEauthorblockN{Xiaoqin Liu}
\IEEEauthorblockA{\textit{Anhui Institute of Optics and Fine Mechanics} \\
Hefei, China \\
xqliu@aiofm.ac.cn}
\and
\IEEEauthorblockN{Ningquan Weng}
\IEEEauthorblockA{\textit{Anhui Institute of Optics and Fine Mechanics} \\
\textit{University of Science and Technology of China}\\
Hefei, China \\
wnq@aiofm.ac.cn}
}

\maketitle

\begin{abstract}
All-in-One weather image restoration aims to recover images degraded by diverse adverse weather conditions. Many unified methods rely on a global conditioning signal, which can be suboptimal when degradations vary spatially within an image. We propose a degradation-conditioned dyadic Transformer (DCDformer) that performs region-aware processing via two complementary streams. The alignment-centric stream adopts deformable attention to capture locally structured degradations. The cross-scale stream introduces Cross-Scale Linear Log-Normal Attention, which applies degradation-conditioned temperature/bias modulation and cross-scale key/value augmentation to improve long-range context modeling with linear complexity. To couple the two streams, a Degradation-Conditioned Router (DCR) produces a pixel-wise routing map to adaptively integrate the two streams without explicit weather labels, and a Dyadic Confidence Modulator (DCM) further applies confidence-based weighting to the multi-stage integration of paired features. Experiments on WeatherBench, RESIDE-SOTS, and Test2800 demonstrate improvements over unified baselines.
\end{abstract}


\section{Introduction}
Image degradation under adverse weather arises from several physical mechanisms: (i) attenuation of direct transmission and the addition of path airlight radiance induced by scattering in a participating medium, (ii) additive directional streaks introduced by external disturbances, and (iii) near-field opaque occlusions and refractive/reflective specular highlights caused by close-range blockage or reflection. These effects have been extensively studied in atmospheric optics and image formation. To provide a unified description for a single-weather instance, we adopt the following imaging formulation:
\begin{figure}[t]
\centering\includegraphics[width=0.8\linewidth]{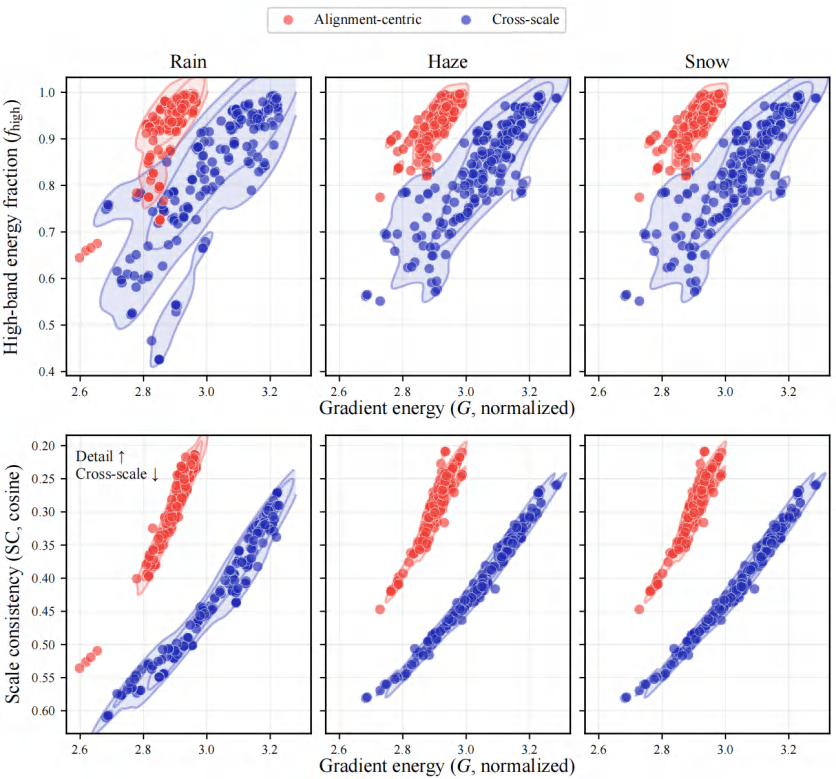}
\caption{Feature-statistics phase spaces of the two streams under rain/fog/snow. The alignment-centric stream is biased toward detail-dominant regions (higher $G$ and $f_{\text{high}}$), while the cross-scale stream correlates with higher scale coherence ($SC$).}
\label{Phase-space visualization}
\end{figure}
\begin{small}
\begin{equation}
\begin{aligned}
I(x) &= J(x)t(x)+A\,[1-t(x)]+S_{\theta}(x)+M(x)R(x),\\
t(x) &= \exp\!\big(-\beta d(x)\big).
\end{aligned}
\end{equation}
\end{small}
where $I(x)$ and $J(x)$ denote the observed degraded image and the underlying clean image, respectively. The terms $t(x)$ and $A$ represent the transmission map and the global atmospheric light associated with scattering; $d(x)$ is the scene depth and $\beta$ is the medium extinction coefficient; $S_{\theta}(x)$ models directional streak artifacts; and $M(x)R(x)$ accounts for sparse near-field occlusions or specular highlights via a binary mask $M(x)$ and an intensity map $R(x)$. For a particular sample, only a few primitives are typically dominant, and their presence/severity can vary significantly across spatial locations.
In a single-weather case, only a few components dominate while the remaining terms may be negligible. Nevertheless, due to the depth dependence of $d(x)$, the sparsity of streaks/occlusions, and strong local non-uniformity, real degraded images typically exhibit pronounced spatial heterogeneity and scale variation.

\begin{figure}[ht]
\centering{\includegraphics[width=\linewidth]{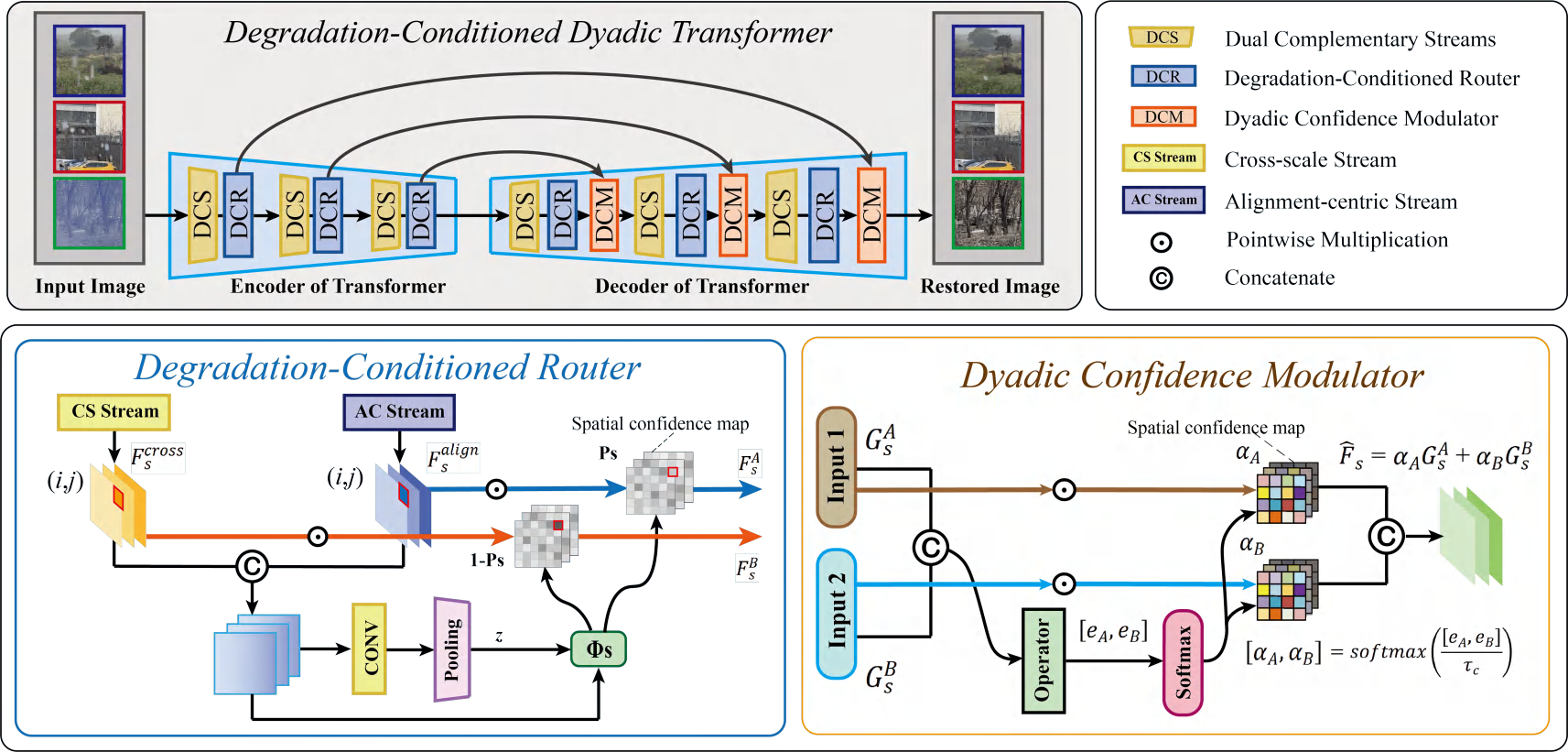}}
\caption{Overall Architecture of DCDformer. 
\label{overallDCDFormer}} 
\end{figure}
Motivated by this observation, we propose DCDformer (Degradation-Conditioned Dyadic Transformer), which constructs two complementary feature pathways in parallel within a unified backbone. The Alignment-centric stream emphasizes deformable alignment and local context aggregation, enabling robust characterization of sparse and strongly directional local degradations. The Cross-scale stream emphasizes cross-window and cross-scale interactions to strengthen global structure modeling and scale coherence. Moreover, we introduce a degradation-conditioned routing module to generate pixel-wise spatial priors, and perform confidence-guided weighting for soft selection, allowing pixel-adaptive processing without relying on explicit weather labels.
To quantify the discrepancy between local-detail variation and cross-scale structural coherence under different weather degradations, we introduce three statistics: gradient energy $G$, high-frequency energy ratio $f_{\text{high}}$, and scale consistency $SC$. Given a feature map $X\in\mathbb{R}^{H\times W}$, the gradient energy is defined as
\begin{small}
\begin{equation}
G(X)=\frac{1}{HW}\sum_{i=1}^{H}\sum_{j=1}^{W}\left\|\nabla X(i,j)\right\|_2^{2},
\end{equation}
\end{small}
where $\nabla X=(\partial_x X,\partial_y X)$ denotes the 2D spatial gradient (implemented with standard finite differences or Sobel filters), measuring the strength of local edges/textures. Let $X_f(u,v)$ be the 2D discrete Fourier transform of $X$. We define the high-frequency region $\Omega_{\text{high}}=\{(u,v)\mid \rho(u,v)>f_c\}$ with $\rho(u,v)=\sqrt{u^2+v^2}$, and compute
\begin{small}
\begin{equation}
f_{\text{high}}(X)=\frac{\sum_{(u,v)\in \Omega_{\text{high}}}\left|X_f(u,v)\right|^2}
{\sum_{(u,v)}\left|X_f(u,v)\right|^2+\varepsilon},
\end{equation}
\end{small}
which reflects the proportion of signal energy in high-frequency components and is thus associated with fine streaks, noise, and sharp edges. Furthermore, let $D_r(\cdot)$ and $U_r(\cdot)$ denote downsampling and upsampling with ratio $r$, respectively. We define a scale-loop signal $X^{\downarrow\uparrow}=U_r(D_r(X))$ and the scale consistency as
\begin{small}
\begin{equation}
SC(X)=\frac{\left\langle \mathrm{vec}(X),\, \mathrm{vec}\!\left(X^{\downarrow\uparrow}\right)\right\rangle}
{\left\|\mathrm{vec}(X)\right\|_2\,\left\|\mathrm{vec}\!\left(X^{\downarrow\uparrow}\right)\right\|_2+\varepsilon}.
\end{equation}
\end{small}
Intuitively, $SC$ measures how well the signal is preserved under scale transformation, thereby reflecting the stability of global structure and cross-scale coherence. As shown in Fig.~\ref{Phase-space visualization}, under rain/fog/snow degradations, the two pathways exhibit consistent separation in the feature-statistics phase spaces defined by $(f_{\text{high}}, G)$ and $(SC, G)$: the Alignment-centric stream tends to concentrate in regions with stronger detail-related indicators (higher $f_{\text{high}}$ and $G$), while the Cross-scale stream tends to concentrate in regions with higher scale consistency. This observation provides empirical evidence for the complementarity of the proposed dyadic design. In addition, we conduct extensive experiments on weather restoration benchmarks such as WeatherBench and SOTS, achieving competitive quantitative performance and stable cross-degradation generalization.
\begin{figure}[ht]
\centering{\includegraphics[width=\linewidth]{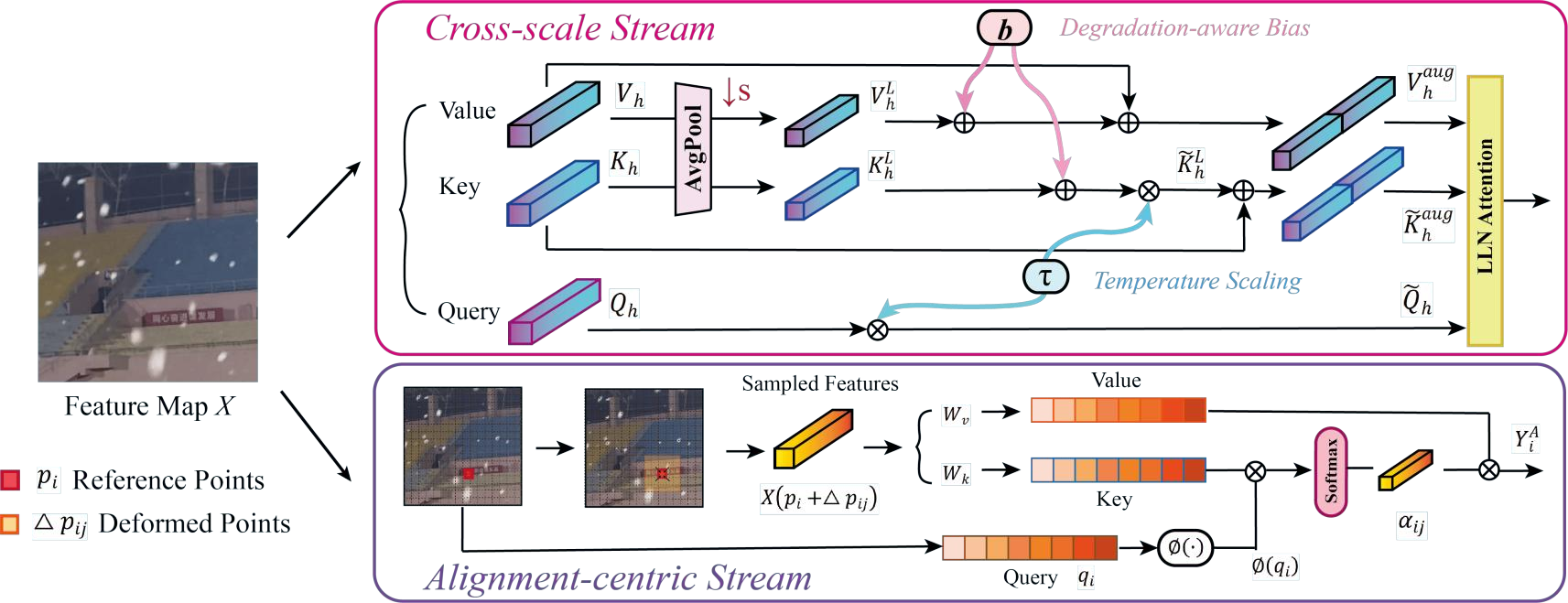}}
\caption{Architecture of Dual Complementary Streams. 
\label{complementary_stream}} 
\end{figure}

\section{Related Work}
\subsection{Image-level conditioning for all-in-one weather restoration}
Unified multi-weather restoration targets a single backbone that accommodates diverse degradations, reducing deployment and maintenance cost. Representative methods largely rely on image-level conditioning: TransWeather injects weather embeddings with learnable queries in an encoder–decoder pipeline \cite{transweather}; PromptIR encodes degradation cues as prompts and modulates features accordingly to improve robustness across types and severities \cite{promptir}; MWFormer further adopts a hypernetwork to generate layer-wise modulation parameters from degradation embeddings, enabling a shared parameter space for multi-weather restoration \cite{mwformer}\cite{li2022all}. Despite their effectiveness, such conditioning is typically applied globally or per-layer, and can be less explicit when degradations are spatially heterogeneous within a single image. In contrast, we promote condition-driven selection to a region-wise form to better handle non-uniform degradation patterns.

\subsection{Two-branch restoration frameworks with local–global complementarity}
Low-level restoration often requires sensitivity to local structural disturbances while preserving long-range consistency. Two-branch designs provide a practical mechanism to reduce representational conflict by assigning complementary roles to different pathways. For example, Interaction-Guided Two-Branch Dehazing couples a CNN pathway for local details with a Transformer pathway for global dependency modeling via explicit interaction \cite{liu2024interaction}; DSTrans models spectral/spatial cues in separate streams before joint representation \cite{dstrans}; CrossViT further illustrates the benefit of dual-branch multi-scale tokens with cross-attention for efficient multi-scale representation \cite{crossvit}. Beyond architectural complementarity alone, we focus on spatially non-uniform weather degradation and introduce degradation-aware spatial control: DCR performs degradation-conditioned routing, while DCM modulates features based on estimated reliability, yielding a more constrained and interpretable division of labor than straightforward feature merging.
\subsection{Inductive biases: deformable sampling and cross-window attention}
Inductive biases that address misalignment and long-range dependency are central to robust vision backbones. Deformable attention aggregates features through data-dependent offsets, improving alignment and sparse focusing under occlusion or geometric variation \cite{deformableattention}; Swin Transformer enables efficient cross-window interaction via hierarchical shifted windows \cite{swin}; MaxViT combines local modeling with sparse global interaction through multi-axis attention within a unified block \cite{maxvit}. Motivated by these designs, we place deformable sampling and cross-window/cross-scale interaction into two parallel pathways, and schedule their contributions through degradation-conditioned routing, better matching region-wise degradation discrepancies even under a single-weather input.

\section{Methods}
\subsection{Overall Architecture}
Given a degraded image $X\in\mathbb{R}^{H\times W\times 3}$, the encoder progressively extracts multi-scale features $\{F_s\}_{s=1}^{S}$.
At each stage $s$, we introduce a \emph{Dual Complementary Streams} (DCS) block that decomposes feature learning into two parallel pathways:
an \emph{Alignment-centric} stream and a \emph{Cross-scale} stream, producing a dyadic feature pair $\big(Y_s^{\mathrm{align}},\,Y_s^{\mathrm{cross}}\big)$.
A \emph{Degradation-Conditioned Router} (DCR$_s$) then performs degradation-aware spatial routing to obtain the stage output $\tilde{F}_s$, which is propagated to the next stage and forwarded to the decoder via skip connections.
During decoding, the network progressively upsamples features and integrates encoder information across scales, finally reconstructing the restored image $\hat{X}$ (Fig.~\ref{overallDCDFormer}).
\subsection{Dual Complementary Streams}
In all-in-one weather restoration, degradations often simultaneously involve \emph{local disturbances} (e.g., streaks, occlusions, misalignment) and
\emph{cross-scale/long-range consistency requirements} (e.g., global structure and color consistency).
When a single pathway is forced to handle both local modeling and long-range aggregation, coupling in receptive fields, sampling patterns, and inductive biases may lead to representational conflict.
Motivated by this observation, we build at each stage $s$ a pair of parallel and complementary pathways (DCS, Fig.~\ref{complementary_stream}):
the \emph{Alignment-centric} stream focuses on local alignment, while the \emph{Cross-scale} stream focuses on cross-scale structural modeling.


\begin{small}
\begin{table*}[ht]
\centering
\small
\setlength{\tabcolsep}{1pt}
\renewcommand{\arraystretch}{1.2}
\caption{Comparison of quantitative results on Weatherbench datasets. FLOPs are computed with input size $256\times256$. Red and blue numbers denote the best and second-best results in each metric column, respectively.}
\label{tab:weatherbench}
\resizebox{0.77\linewidth}{!}{%
\begin{tabular}{|c|c|c|c|c|c|c|c|c|c|c|c|}
\hline
\multirow{2}{*}{\textbf{Type}} &
\multirow{2}{*}{\textbf{Methods}} &
\textbf{PSNR} & \textbf{SSIM} &
\textbf{PSNR} & \textbf{SSIM} &
\textbf{PSNR} & \textbf{SSIM} &
\textbf{PSNR} & \textbf{SSIM} &
\cellcolor{CompHdr}\textbf{\#Param} &
\cellcolor{CompHdr}\textbf{\#FLOPs} \\
\cline{3-10}
& &
\multicolumn{2}{c|}{\cellcolor{FogHdr}\textbf{Weatherbench-fog}} &
\multicolumn{2}{c|}{\cellcolor{RainHdr}\textbf{Weatherbench-rain}} &
\multicolumn{2}{c|}{\cellcolor{SnowHdr}\textbf{Weatherbench-snow}} &
\multicolumn{2}{c|}{\cellcolor{AvgHdr}\textbf{Average}} &
\cellcolor{CompHdr} & \cellcolor{CompHdr} \\
\hline

\textbf{Dehazing Task} & DehazeFormer
& \fog{\tblue{24.1151}} & \fog{\tblue{0.7447}}
& \rain{\tblue{36.0537}} & \rain{\tblue{0.9539}}
& 28.8771 & 0.8492
& \avg{\tblue{29.6820}} & 0.8493
& 25.44M & 279.7G \\
\hline

\multirow{2}{*}{\textbf{Deraining Task}} & DRSformer
& 19.9543 & 0.6944
& 33.9784 & 0.9426
& 27.9988 & 0.8358
& 27.3105 & 0.8243
& 33.65M & 242.9G \\
\cline{2-12}
& NeRD-Rain
& 21.5155 & 0.7184
& 35.7362 & 0.9503
& 28.8665 & 0.8507
& 28.7061 & 0.8398
& 22.89M & 156.3G \\
\hline

\textbf{Desnowing Task} & SnowFormer
& 22.7099 & 0.7362
& 35.1831 & 0.9514
& \snow{\tul{29.3002}} & \snow{\tul{0.8678}}
& 29.0644 & \avg{\tul{0.8518}}
& \comp{\tblue{8.38M}} & \comp{\tul{19.4G}} \\
\hline

\multirow{6}{*}{\makecell[c]{\textbf{Multi-task}\\\textbf{Image}\\\textbf{Restoration}}}
& AdaIR
& 23.0837 & 0.7311
& 34.8685 & 0.9458
& 28.4436 & 0.8372
& 28.7986 & 0.8380
& 28.77M & 147.5G \\
\cline{2-12}
& Restormer
& 19.3049 & 0.6866
& 34.4895 & 0.9448
& 27.9500 & 0.8360
& 27.2481 & 0.8225
& 26.10M & 174.7G \\
\cline{2-12}
& MPRNet
& \fog{\tul{23.2662}} & 0.7393
& \rain{\tred{36.1419}} & \rain{\tul{0.9537}}
& 29.1765 & 0.8598
& \avg{\tul{29.5282}} & 0.8509
& \comp{\tred{3.64M}} & 148.6G \\
\cline{2-12}
& TransWeather
& 19.7904 & 0.6800
& 29.3372 & 0.9034
& 24.9631 & 0.7959
& 24.6969 & 0.7931
& 21.90M & \comp{\tred{5.6G}} \\
\cline{2-12}
& PromptIR
& 21.1132 & 0.7128
& 34.5374 & 0.9443
& 27.9270 & 0.8363
& 27.8592 & 0.8311
& 32.96M & 158.0G \\
\cline{2-12}
& DiffUIR
& 22.7374 & \fog{\tul{0.7439}}
& 35.9333 & \rain{\tred{0.9547}}
& \snow{\tred{29.5040}} & \snow{\tblue{0.8696}}
& 29.3916 & \avg{\tred{0.8561}}
& 36.26M & \comp{\tblue{9.9G}} \\
\hline

\multicolumn{2}{|c|}{\textbf{Ours}}
& \fog{\tred{24.4324}} & \fog{\tred{0.7455}}
& \rain{\tul{36.0170}} & 0.9515
& \snow{\tblue{29.3005}} & \snow{\torange{0.8698}}
& \avg{\tred{29.9166}} & \avg{\tblue{0.8556}}
& \comp{\tul{17.52M}} & 45.3G \\
\hline
\end{tabular}
}
\end{table*}
\end{small}

Fig.~\ref{Phase-space visualization} provides an empirical observation: under Rain/Fog/Snow degradations, the two pathways exhibit stable separation in a phase space constructed by
detail-related statistics (e.g., high-frequency energy ratio, gradient energy) and cross-scale consistency statistics (e.g., scale consistency, SC).
This suggests degradation-stable representation tendencies, supporting subsequent adaptive modulation of dyadic features.
Formally, given the stage input feature $H_s$, the two parallel mappings are defined as
\begin{small}
\begin{equation}
Y_s^{\mathrm{align}} = A_s(H_s), \qquad
Y_s^{\mathrm{cross}} = B_s(H_s),
\end{equation}
\end{small}
and DCR produces the stage output
\begin{small}
\begin{equation}
\tilde{F}_s = DCR_s\!\left(Y_s^{\mathrm{align}},\,Y_s^{\mathrm{cross}}\right).
\end{equation}
\end{small}
Here, $H_s$, $Y_s^{\mathrm{align}}$, $Y_s^{\mathrm{cross}}$, and $\tilde{F}_s$ are all in $\mathbb{R}^{h_s \times w_s \times c_s}$. On the encoder side, we set $H_s=F_s$, and the output is downsampled and fed into the next stage:
\begin{small}
\begin{equation}
F_{s+1} = D_s(\tilde{F}_s).
\end{equation}
\end{small}
On the decoder side, we set $H_s=U_s$, where $U_s$ is obtained by integrating the upsampled feature and the encoder skip feature:
\begin{small}
\begin{equation}
U_s = DCM_s\!\left(u_s(\tilde{F}_{s+1}),\,F_s\right),
\end{equation}
\end{small}
where $u_s(\cdot)$ denotes upsampling.
We then apply DCS and DCR at stage $s$:
\begin{small}
\begin{equation}
\begin{aligned}
    Y_s^{\mathrm{align}} = A_s(U_s), \qquad
Y_s^{\mathrm{cross}} = B_s(U_s), \\
\tilde{F}_s = DCR_s\!\left(Y_s^{\mathrm{align}},\,Y_s^{\mathrm{cross}}\right).
\end{aligned}
\end{equation}
\end{small}
\subsubsection{Alignment-centric stream}
The Alignment-centric stream targets degradations with pronounced local irregularities (e.g., rain streaks, local occlusions, and misalignment) and
emphasizes content-adaptive sampling and alignment.
We adopt deformable attention as the core operator: by learning sampling offsets, feature aggregation focuses on local neighborhoods that are most relevant to the current query position.

For a spatial position $p_i$, the output is written as
\begin{small}
\begin{equation}{
\begin{aligned}
    Y_i^{\mathrm{align}}
=\sum_{j=1}^{K}\alpha_{ij}\, W_v\, H_s\!\left(p_i+\Delta p_{ij}\right),\\
\alpha_{ij}=\mathrm{softmax}_{j}\!\Big(
\big(\phi(q_i)\big)^{\top} W_k\, H_s(p_i+\Delta p_{ij})
\Big),
\end{aligned}}
\end{equation}
\end{small}
where $\{\Delta p_{ij}\}_{j=1}^{K}$ are learnable offsets and $\alpha_{ij}$ are attention weights over sampled points.

\subsubsection{Cross-scale stream}
The Cross-scale stream models cross-window and cross-scale long-range dependencies without introducing quadratic complexity.
We build the cross-scale attention upon Linear Log-Normal Attention (LLN)\cite{linear}, and introduce two enhancements tailored for unified multi-weather restoration while keeping linear complexity.

\textbf{(a) Degradation-aware temperature and bias.}

For each attention head $h$, we generate degradation-conditioned modulation parameters (a temperature factor and bias terms) to adjust the statistical scale and center of features:
\begin{small}
\begin{equation}
\tilde{Q}_h = \tau_h \cdot \mathrm{Norm}(Q_h) + b_h^{(Q)}, 
\tilde{K}_h = \tau_h \cdot \mathrm{Norm}(K_h) + b_h^{(K)},
\end{equation}
\end{small}
where $\mathrm{Norm}(\cdot)$ denotes a normalization operator, $\tau_h$ controls the concentration of the attention distribution, and
$b_h^{(Q)}, b_h^{(K)}$ compensate for degradation-dependent statistical shifts.

\textbf{(b) Cross-scale augmentation.}

To incorporate larger-context information within a single attention computation, we construct low-resolution keys/values by average pooling:
\begin{small}
\begin{equation}
K_h^{L}=\mathrm{AvgPool}(K_h; s), \qquad
V_h^{L}=\mathrm{AvgPool}(V_h; s).
\end{equation}
\end{small}
We then form the augmented key/value as
\begin{small}
\begin{equation}
\tilde{K}_h^{\mathrm{aug}} = \big[\tilde{K}_h;\,\tilde{K}_h^{L}\big], \qquad
V_h^{\mathrm{aug}} = \big[V_h;\,V_h^{L}\big],
\end{equation}
\end{small}
where $\tilde{K}_h^{L}$ applies the same normalization and modulation as in (a).

Finally, the cross-scale LLN attention for head $h$ is computed as
\begin{small}
\begin{equation}
\mathrm{Attn}^{(h)}_{\mathrm{CS\mbox{-}LLN}}(q_i)=
\frac{
f(\tilde{q}_{i,h})^{\top}\Big(\sum_{j} f(\tilde{k}^{\mathrm{aug}}_{j,h})\,(v^{\mathrm{aug}}_{j,h})^{\top}\Big)
}{
f(\tilde{q}_{i,h})^{\top}\Big(\sum_{j} f(\tilde{k}^{\mathrm{aug}}_{j,h})\Big)
},
\end{equation}
\end{small}
where $\tilde{q}_{i,h}$ is the $i$-th token of $\tilde{Q}_h$, and $\tilde{k}^{\mathrm{aug}}_{j,h}$, $v^{\mathrm{aug}}_{j,h}$ are the $j$-th tokens of $\tilde{K}_h^{\mathrm{aug}}$ and $V_h^{\mathrm{aug}}$, respectively.
The mapping $f(\cdot)$ denotes the log-normal feature embedding in LLN.
If the number of high-resolution tokens is $N$ and the pooled tokens are $N'$, concatenation yields $N+N'$ keys/values, and the complexity remains linear in $N+N'$.
\begin{figure*}[t]
\centering{\includegraphics[width=0.8\textwidth]{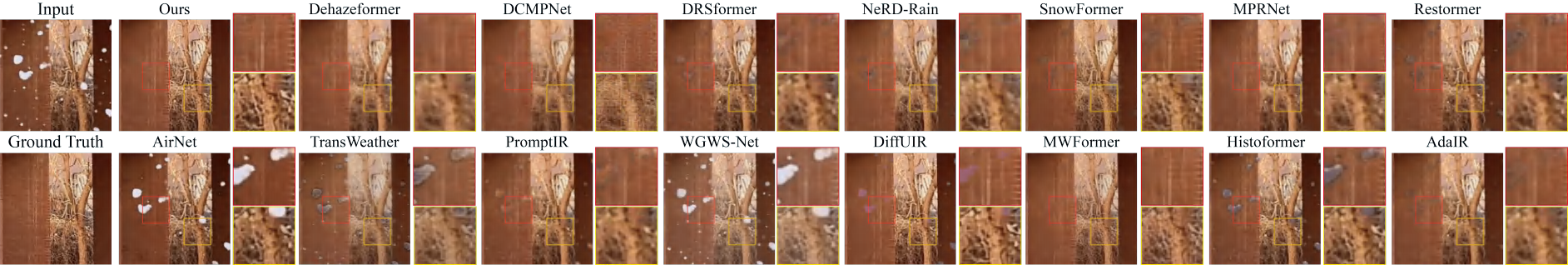}}
\caption{Comparison on Weatherbench-snow. 
\label{530_compare}} 
\end{figure*}
\begin{figure*}[t]
\centering{\includegraphics[width=0.8\textwidth]{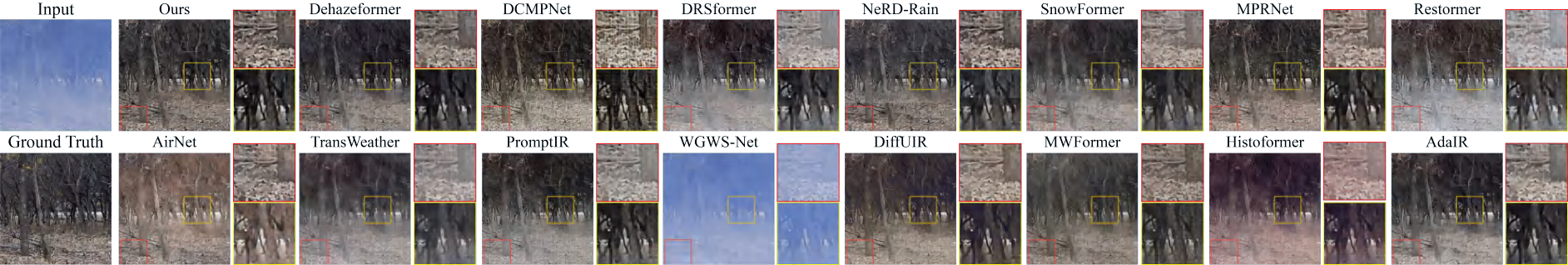}}
\caption{Comparison on Weatherbench-fog. 
\label{112_compare}} 
\end{figure*}
\begin{figure*}[t]
\centering{\includegraphics[width=0.8\textwidth]{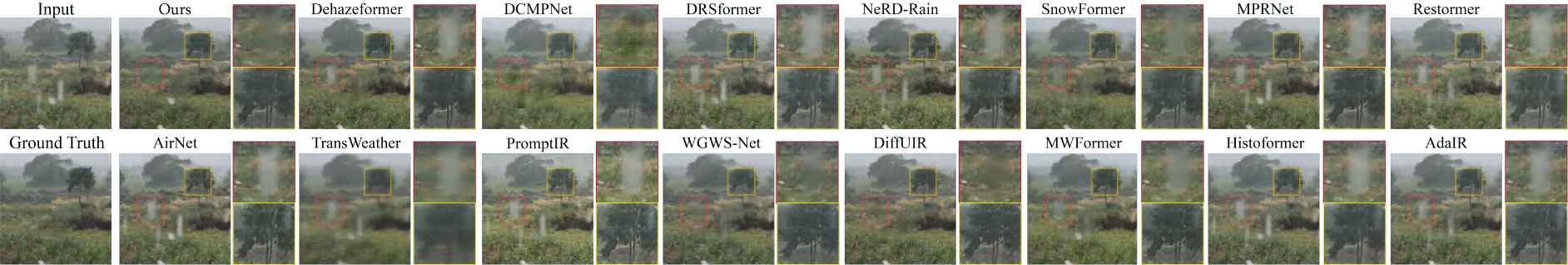}}
\caption{Comparison on Weatherbench-rain. 
\label{393_compare}} 
\end{figure*}
\subsection{Reliability and Contribution Modulation in Dyadic Streams}
Parallel branching alone is insufficient for reliable restoration under diverse degradations.
The model requires (i) spatially adaptive routing between complementary streams and (ii) confidence-guided weighting when integrating cross-stage information.
We therefore introduce two lightweight components: the \emph{Degradation-Conditioned Router} (DCR) for pixel-wise routing, and the
\emph{Dyadic Confidence Modulator} (DCM) for confidence-guided modulation of dyadic inputs.
Both modules are trained end-to-end without extra supervision.

\subsubsection{Degradation-Conditioned Router (DCR)}
Let the shallow feature be $F_1\in\mathbb{R}^{H\times W\times c_1}$.
We obtain a global degradation embedding by convolutional projection and global average pooling:
\begin{small}
\begin{equation}
z=\mathrm{GAP}\big(\psi(F_1)\big)\in\mathbb{R}^{d_z},
\end{equation}
\end{small}
where $\psi(\cdot)$ is a $3\times 3$ convolution.
At stage $s$, we combine $z$ with the current input feature $H_s$ and generate a scale-aware spatial prior map:
\begin{small}
\begin{equation}
P_s=\sigma\big(\phi_s(H_s; z)\big),
\end{equation}
\end{small}
where $\sigma(\cdot)$ is the sigmoid function and $\phi_s(\cdot)$ is implemented by lightweight convolutions and point-wise mappings.
DCR performs pixel-wise routing as
\begin{small}
\begin{equation}
\tilde{F}_s
= P_s \odot Y_s^{\mathrm{align}} + (1-P_s)\odot Y_s^{\mathrm{cross}},
\end{equation}
\end{small}
where $\odot$ denotes element-wise multiplication.

\subsubsection{Dyadic Confidence Modulator (DCM)}
Given a dyadic input pair $\big(G_s^{A}, G_s^{B}\big)$, DCM assigns confidence coefficients according to the current content (and optionally $z$).
We compute scalar scores $e_1$ and $e_2$ via a lightweight scoring function and obtain the confidence coefficients with a temperature-controlled softmax:
\begin{small}
\begin{equation}
[\alpha_1,\alpha_2]=\mathrm{softmax}\!\left(\frac{[e_1,e_2]}{\tau_c}\right),
\end{equation}
\end{small}
where $\tau_c$ is a temperature parameter.
DCM outputs a confidence-modulated combination:
\begin{small}
\begin{equation}
DCM_s(G_s^{A},G_s^{B}) = \alpha_1 G_s^{A}+\alpha_2 G_s^{B}.
\end{equation}
\end{small}
In our decoder, $G_s^{A}$ and $G_s^{B}$ correspond to the upsampled feature and the encoder skip feature at stage $s$.
\section{Experiments}
\subsection{Datasets and Evaluation Metrics}
We evaluate our method on three adverse-weather degradations: fog, rain, and snow.
For training, we use RESIDE-OTS\cite{benchmarking}, Rain14000\cite{removing}, and WeatherBench\cite{weatherbench}.
For testing, we report results on RESIDE-SOTS, Test2800, and WeatherBench (WeatherBench-fog/rain/snow),
covering cross-scene and cross-degradation settings.
We follow the official train/test splits of all datasets and evaluate baselines using released implementations/checkpoints when available, and report PSNR (dB) and SSIM\cite{wang2004image} on identical test splits for fair comparison.

\subsection{Implementation Details}
All experiments are implemented in PyTorch 1.12 with CUDA 11.3 and trained on 4$\times$ NVIDIA RTX 4090 GPUs.
We optimize with AdamW using batch size 8.
During training, we randomly crop $256\times256$ patches and apply standard augmentations (random flips and rotations).
We adopt a warm-up + cosine decay learning-rate schedule: the learning rate linearly increases from $1\times10^{-7}$ to $2\times10^{-4}$ in the first 5 epochs, followed by cosine annealing.
The total loss is
\begin{small}
\begin{equation}
\mathcal{L}_{\text{total}}=\mathcal{L}_{1}+\lambda\,\mathcal{L}_{\text{SSIM}},\quad \lambda=0.5.
\end{equation}
\end{small}
We fix $\lambda = 0.5$ for all datasets so that $L_{\mathrm{SSIM}}$ complements $L_1$ in preserving structure without dominating the overall objective.
\subsection{Comparison with State-of-the-Art Methods}
We compare with task-specific models (e.g., DehazeFormer\cite{dehazeformer}, SnowFormer\cite{snowformer}, DRSformer\cite{drsformer}, NeRD-Rain\cite{nerdrain}),
general-purpose restoration networks (e.g., Restormer\cite{restormer}, MPRNet\cite{mprnet}),
and all-in-one multi-weather methods (e.g., TransWeather, PromptIR, AdaIR\cite{adair}, DiffUIR\cite{diffuir}).
As summarized in Table~\ref{tab:weatherbench}, our method achieves the best Average PSNR on WeatherBench (29.92 dB),
surpassing the second best by 0.23 dB.
We further report competitive results on RESIDE-SOTS and Test2800 (Table~\ref{tab:reside_sots_comp} and Table~\ref{tab:test2800_comp}) and provide qualitative comparisons in Figs.~\ref{530_compare}-\ref{393_compare}.

\begin{table}[htbp]
  \centering
  \caption{Comparison of quantitative results on RESIDE-SOTS datasets.}
  \label{tab:reside_sots_comp}
  \footnotesize
  \setlength{\tabcolsep}{3pt}
  \renewcommand{\arraystretch}{1}
  \resizebox{0.7\linewidth}{!}{%
    \begin{tabular}{|l|c|c|c|c|}
      \hline
      \textbf{Methods} & \textbf{PSNR} & \textbf{SSIM} & \textbf{\#Param} & \textbf{\#FLOPs} \\
      \hline
      DehazeFormer-m & 34.29 & 0.983 & 4.634M  & 48.64G \\
      \hline
      Restormer      & 38.43 & 0.989 & 26.10M  & 174.7G \\
      \hline
      MPRNet         & 24.27 & 0.937 & 3.64M   & 148.6G \\
      \hline
      TransWeather   & 21.32 & 0.885 & 21.90M  & 5.6G \\
      \hline
      Ours           & 38.68 & 0.982 & 17.52M  & 45.3G \\
      \hline
    \end{tabular}%
  }
\end{table}
\begin{table}[htbp]
  \centering
  \caption{Comparison of quantitative results on Test2800 datasets.}
  \label{tab:test2800_comp}
  \footnotesize
  \setlength{\tabcolsep}{3pt}
  \renewcommand{\arraystretch}{1}
  \resizebox{0.6\linewidth}{!}{%
    \begin{tabular}{|l|c|c|c|c|}
      \hline
      \textbf{Methods} & \textbf{PSNR} & \textbf{SSIM} & \textbf{\#Param} & \textbf{\#FLOPs} \\
      \hline
      Restormer & 34.18 & 0.944 & 26.10M & 174.7G \\
      \hline
      MPRNet    & 33.64 & 0.938 & 3.64M  & 148.6G \\
      \hline
      MSPFN     & 32.82 & 0.930 & 13.22M & 595.5G \\
      \hline
      Ours      & 34.18 & 0.947 & 17.52M & 45.3G \\
      \hline
    \end{tabular}%
  }
\end{table}

\begin{table}[htbp]
  \centering
  \caption{Ablation on the Dual Complementary Streams and the Cross-scale Stream on RESIDE-SOTS.}
  \label{tab:ablation_dcs_csa}
  \footnotesize
  \setlength{\tabcolsep}{3pt}
  \renewcommand{\arraystretch}{1}
  \resizebox{0.4\linewidth}{!}{%
    \begin{tabular}{|l|c|c|}
      \hline
      \textbf{Methods} & \textbf{PSNR} & \textbf{SSIM} \\
      \hline
      Align-only      & 37.84 & 0.975 \\
      \hline
      Cross-only      & 37.06 & 0.954 \\
      \hline
      w/o $\tau$ \& Bias & 36.96 & 0.938 \\
      \hline
      w/o CSA         & 37.55 & 0.951 \\
      \hline
      Ours (Full)     & 38.68 & 0.982 \\
      \hline
    \end{tabular}%
  }
\end{table}
\begin{table}[htbp]
  \centering
  \caption{Ablation on the Degradation-Conditioned Router (DCR) and the Dyadic Confidence Modulator (DCM) on RESIDE-SOTS.}
  \label{tab:ablation_dcr_dcm}
  \footnotesize
  \setlength{\tabcolsep}{3pt}
  \renewcommand{\arraystretch}{1}
  \resizebox{0.45\linewidth}{!}{%
    \begin{tabular}{|l|c|c|c|}
      \hline
      \textbf{Methods} & \textbf{PSNR} & \textbf{SSIM} & \textbf{\#Param} \\
      \hline
      w/o DCR & 37.33 & 0.961 & 17.22M \\
      \hline
      w/o DCM & 36.68 & 0.952 & 16.15M \\
      \hline
      Ours    & 38.68 & 0.982 & 17.52M \\
      \hline
    \end{tabular}%
  }
\end{table}


\subsection{Ablation Studies}
We first ablate the proposed Dual Complementary Streams (DCS) by retaining only the Alignment-centric stream (Align-only) or only the Cross-scale stream (Cross-only).
As shown in Table~\ref{tab:ablation_dcs_csa}, both single-stream variants consistently underperform the full model, validating the necessity of explicit complementarity.
In the same table, we further verify the contributions of key components in the cross-scale LLN attention, including learnable temperature/bias and cross-scale K/V augmentation.
\begin{figure}[t]
\centering\includegraphics[width=0.8\linewidth]{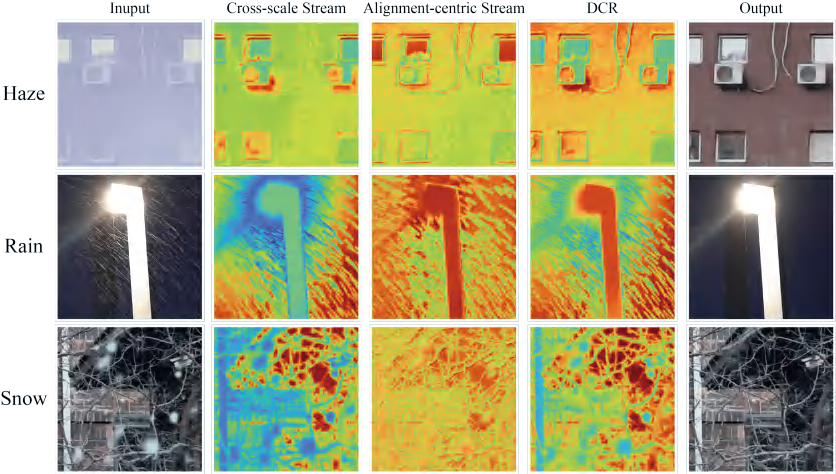}
\caption{Activation energy map visualization of the Cross-scale stream, Alignment-centric stream, and DCR. Warmer colors indicate higher activation. The maps are computed from intermediate feature magnitudes by channel-wise averaging.}
\label{visualizasion_CAM}
\end{figure}
We also evaluate degradation-aware spatial control via DCR and reliability-aware modulation via DCM (Table~\ref{tab:ablation_dcr_dcm}).
Removing either component leads to consistent drops, indicating their roles in region-wise adaptation and stable feature integration.
We visualize intermediate activations (Alignment stream, Cross-scale stream, and DCR-aggregated features) in Fig.~\ref{visualizasion_CAM} to illustrate their complementary behaviors.
\section{Conclusion}
We present DCDformer, a unified image restoration framework for adverse weather degradations (e.g., fog, rain, and snow). The proposed model decomposes feature learning into two complementary streams: an alignment-centric stream for local structure modeling and a cross-scale stream for long-range context aggregation. We introduce degradation-conditioned Cross-Scale Linear Log-Normal Attention to support global aggregation with linear computational complexity. To couple the streams, DCR generates pixel-wise routing priors, and DCM applies dyadic confidence-based reweighting during multi-stage integration of paired features. Experiments on WeatherBench, RESIDE-SOTS, and Test2800 demonstrate favorable performance–efficiency trade-offs against unified baselines. Future work will focus on learning more expressive degradation representations and improving generalization to real-world weather conditions.

\end{document}